\documentclass{article}

\usepackage[preprint]{neurips_2026}

\usepackage[utf8]{inputenc} % allow utf-8 input
\usepackage[T1]{fontenc}    % use 8-bit T1 fonts
\usepackage{hyperref}       % hyperlinks
\usepackage{url}            % simple URL typesetting
\usepackage{booktabs}       % professional-quality tables
\usepackage{amsfonts}       % blackboard math symbols
\usepackage{nicefrac}       % compact symbols for 1/2, etc.
\usepackage{microtype}      % microtypography
\usepackage{wrapfig}
\usepackage{enumitem}

\usepackage{caption}
\usepackage{subcaption}
\usepackage{booktabs}
\usepackage{multirow}
\usepackage{colortbl}
\usepackage[ruled,linesnumbered]{algorithm2e}
\usepackage{amsmath}
\usepackage{graphicx} % 用于插入图片
\usepackage{float} % 控制浮动体的位置
\usepackage{xcolor}

\title{Fisher-Hessian Based Mixed-Format Quantization}

\author{%
  Yutong Liu\textsuperscript{1} \quad
  Wen Li\textsuperscript{2} \quad
  Cairong Zhao\textsuperscript{1}\thanks{Corresponding author: \texttt{zhaocairong@tongji.edu.cn}.} \quad
  Guosheng Hu\textsuperscript{2} \\
  \normalfont\textsuperscript{1}School of Computer Science and Technology, Tongji University,\\
  \normalfont Shanghai 201804, China \\
  \normalfont\textsuperscript{2}School of Engineering Math and Technology, University of Bristol,\\
  \normalfont BS8 1QU, UK
}

\begin{document}

\maketitle

\begin{abstract}
% Large Language Models (LLMs) excel across diverse natural language processing tasks, but their massive parameter count hinders deployment and limits the inference speed. Quantization offers a practical pathway to reduce memory and accelerate inference, and 4-bit quantization has received widespread attention as a current research hotspot. We find that the two basic 4-bit formats, INT4 and FP4, exhibit complementary strengths due to their differing degrees of uniformity: INT4 performs better on uniform distributions, whereas FP4 is more suitable for relatively non-uniform distributions.
% In this paper, we introduce Fisher-Hessian Based Mixed-Format Quantization (FH-MFQ), which integrates INT4 and FP4 within a unified quantization framework to maximize model performance.
% We first quantitatively verify the complementarity of INT4 and FP4 under different uniformity of weight distributions, especially under rotations, which is commonly used in LLM quantization. 
% Based on this insight, we propose a unified mixed-format framework with a novel Fisher–Hessian based importance metric that adaptively chooses the optimal format. In addition, our method is compatible with existing quantization techniques to further improve their performance. We evaluate our methods on zero-shot tasks and wikitext-2 PPL performance with LLaMA-2 and LLaMA-3 families. Results demonstrate that our method consistently and greatly outperforms either individual format, showing the effectiveness of our solution.
Large Language Models (LLMs) achieve remarkable performance but remain challenging to deploy due to their massive parameter scale. While 4-bit quantization offers a promising solution, existing methods typically adopt a single-format (e.g., INT4) paradigm, which is suboptimal under heterogeneous weight distributions. 
In this work, we identify that uniform INT4 format and non-uniform FP4 exhibit complementary representational properties, and that enforcing a single format leads to a representation mismatch that is not effectively addressed by existing techniques.
To address this issue, we propose Fisher-Hessian Based Mixed-Format Quantization (FH-MFQ), a framework that adaptively selects quantization formats at the channel level. Our method is based on a novel Fisher-weighted Hessian formulation that captures both parameter importance and inter-parameter dependencies, providing a principled criterion for format selection. 
Notably, FH-MFQ can be seamlessly integrated into existing quantization pipelines as a plug-and-play module, further enhancing their performance.
Experiments on LLaMA-2 and LLaMA-3 demonstrate that FH-MFQ consistently outperforms INT4, FP4, and recent mixed-format methods across perplexity and zero-shot tasks, achieving up to 1.19 perplexity improvement on WikiText2. 
Our code will be available upon acceptance.

\end{abstract}
\section{Introduction}
% 1. complementory of int and fp
% 2. fisher and hessian why
% 3. 

% p1. quantisation for llm, 8-bit quantisation succeed, 4-bit is current research focus. in particular,  transformation-based quantisation like spinquant  achieves very strong performance. transformation include, rotation, scaling...
% 
% p2. int8, int4 quantisation

% p3. fp4, fp8 quantisation

% 这一段讲述4-bit量化的重要性
Large Language Models (LLMs) have demonstrated powerful capabilities across diverse tasks~\cite{touvron2023llama2,llama3herd2024,brown2020language}, yet their immense parameter scale poses significant challenges for deployment on resource-constrained hardware. While 8-bit quantization has already achieved considerable success~\cite{dettmers2022gpt3,xiao2023smoothquant}, 
% 4-bit quantization still leaves room for exploration~\cite{frantar2022gptq,chee2023quip,tseng2024quip2}. 
4-bit quantization remains less explored and more challenging~\cite{frantar2022gptq,chee2023quip,tseng2024quip2}. Recent hardware advances, such as the NVIDIA Blackwell architecture, have introduced native support for 4-bit data formats (e.g., NVFP4), further motivating the study of low-bit quantization.

% 然后讲，现在大部分方法都局限在单一量化精度，要么int4，要么fp4
% \li{As the bit-width shrinks, the representation space becomes extremely limited, with only 16 discrete levels to approximate complex weight distributions. 
% Although existing 4-bit quantization methods achieve promising performance, many rely on auxiliary mechanisms such as codebooks~\cite{kim2023squeezellm,zhangleanquant} or sparsity~\cite{frantar2023sparsegpt}, which introduce additional storage and computational overhead.}
As the bit-width shrinks, only 16 discrete levels for 4-bit quantization are available to approximate complex weight distributions, making the choice of data representation critical. Existing methods typically adopt a single-format paradigm, quantizing all weights into either uniform INT4 \cite{frantar2022gptq,lin2024awq,liu2024spinquant} or non-uniform FP4 (E2M1) \cite{liu2023llm}. We deeply explore these two formats, and find that they are inherently suited to different distribution regimes: INT4 is effective for uniformly distributed values but struggles with outliers, whereas FP4 better accommodates outliers yet compromises mid-range precision (detailed in  Sec.~\ref{sec:complementarity}). Consequently, enforcing a single format leads to a representation mismatch under heterogeneous weight distributions, which is highly underexplored even by state-of-the-art quantization techniques~\cite{frantar2022gptq,chee2023quip,tseng2024quip2,shao2023omniquant,xiao2023smoothquant}.

\begin{wraptable}{r}{0.45\linewidth}
\vspace{-23pt}
\centering
\small
\setlength{\tabcolsep}{4pt}
\begin{tabular}{l|ccc}
\toprule
% \textbf{Method} & \textbf{w/o rot.} & \textbf{w/ rot.}\\
\textbf{Method} & \textbf{w/o Rotation} & \textbf{w/ Rotation}\\ %这里写rot. 和后面统一，还是写rotation更清晰
\midrule
RTN & 8.22 / \textbf{7.35} &  \textbf{7.60} / 7.70 \\
GPTQ~\cite{frantar2022gptq} & 7.14 / \textbf{7.01} & \textbf{6.62} / \textbf{6.62} \\
\bottomrule
\end{tabular}
\vspace{-6pt}
% \caption{Comparison of  (INT4 / FP4) perplexity. \textbf{rot.} denotes rotation processing.}
\caption{Comparison of  (INT4 / FP4) on WikiText2 perplexity~($\downarrow$) with LLaMA-3.1-8B.}
\label{tab:teaser}
\vspace{-12pt}
\end{wraptable}

More importantly, we show that the complementary properties of INT4 and FP4 are not limited to isolated or idealized settings, but persist under both vanilla and state-of-the-art quantization pipelines.
%as shown in Tab.~\ref{tab:teaser}. 
%**INT4 FP4 better, Rotation, INT4.**
% 描述一下表的结果
As shown in Tab.~\ref{tab:teaser} on WikiText2 perplexity using LLaMA-3.1-8B, FP4 outperforms INT4 without rotation, while INT4 becomes more effective after rotation, where the rotation is implemented using QuaRot~\cite{ashkboos2024quarot}, revealing their complementary behavior towards varying weight distribution uniformity.
This complementary behavior indicates that mixed-format quantization provides an overlooked opportunity for improving low-bit quantization, offering consistent performance gains in practical LLM deployment beyond existing optimization strategies verified in our experimental results in Sec.~\ref{sec:results}.
A very early work, MoFQ~\cite{zhang2024integer}, attempts to exploit this complementarity by selecting between INT4 and FP4 at the layer level by comparing weight quantization error (MSE). 
% \li{**However, MoFQ does not investigate deeply the complementarity, including the effectiveness of complementarity on different streams of quantization solutions**.}
However, MoFQ does not deeply investigate the complementary properties of INT4 and FP4, particularly their effectiveness across different quantization pipelines.
Moreover, MoFQ performs format selection at a coarse level, implicitly assuming that weights within a layer share similar distribution characteristics and contribute equally to model performance. Such assumptions are often violated in practice due to significant channel-level heterogeneity. 
More critically, this limitation is not merely due to the choice of granularity. Even under finer-grained settings, MSE-based criteria remain poorly aligned with the model objective, as they treat all parameters uniformly and fail to capture their varying importance. Consequently, they cannot effectively capture the conditions under which INT4 or FP4 is preferable, limiting the ability to fully exploit their complementary behavior.
\begin{wrapfigure}{r}{0.35\textwidth}
  \vspace{-22pt}
  \centering
  \includegraphics[width=0.35\textwidth]{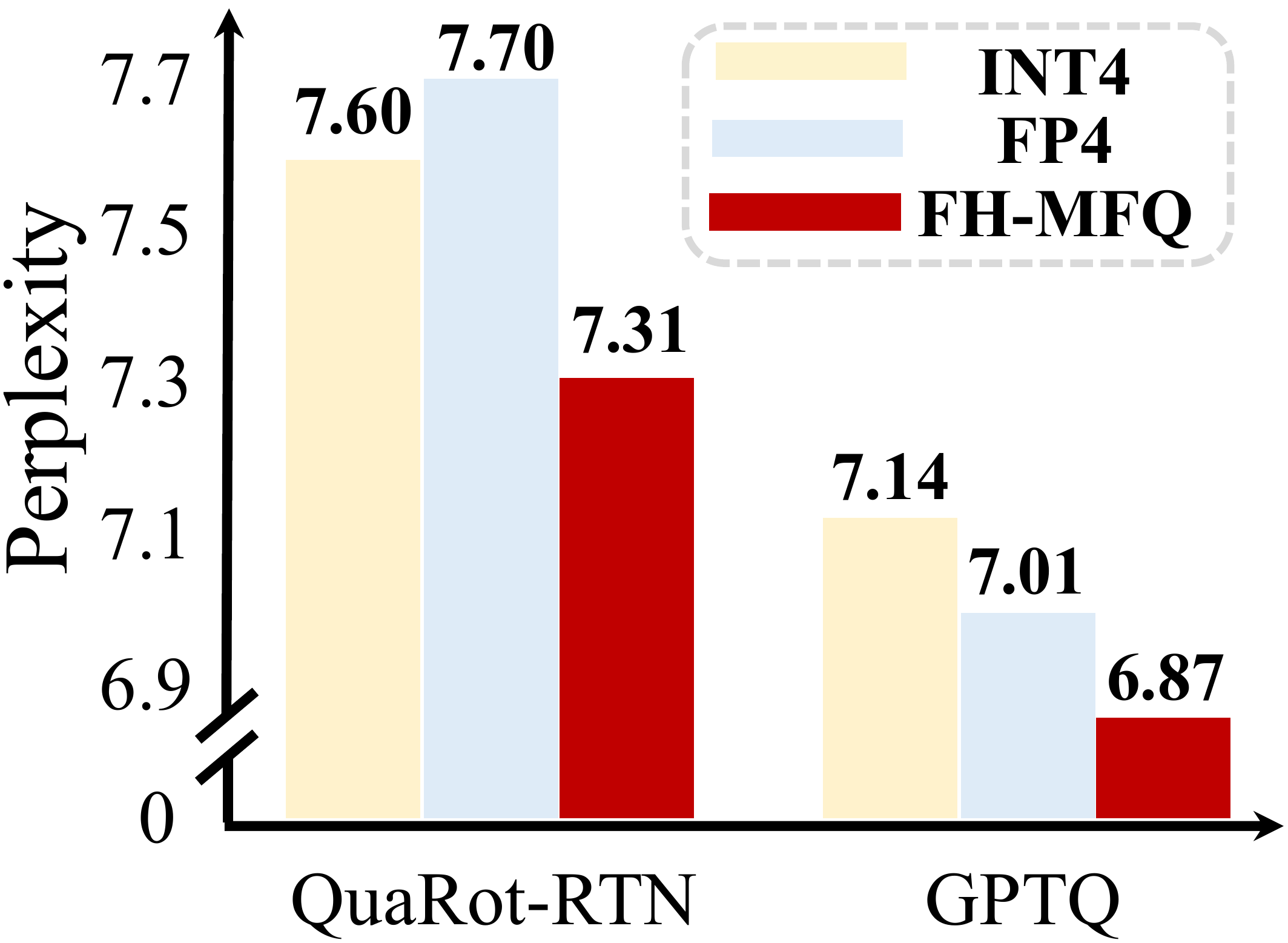}
  \vspace{-16pt}
  \caption{WikiText2 perplexity~($\downarrow$) on LLaMA-3.1-8B under RTN with QuaRot and GPTQ.}
  \label{teaser}
  \vspace{-12pt}
\end{wrapfigure}

% 前面已经分别讲述了1. 4-bit量化的意义； 2. int4, fp4具有互补性质； 3. 需要channel级的量化选择； 4. mse不能衡量重要性。
% 这一段要引出我们的创新点了，先说我们是一个分通道量化的方法，提出了一种新颖的能衡量重要性的指标。具体来说，我们首先分析了xxx，然后发现xx，因此我们提出xx指标。该指标通过xx，实现xx。
In this paper, we propose Fisher-Hessian Based Mixed-Format Quantization (FH-MFQ), a novel framework that adaptively selects quantization formats at the channel level. After analyzing the limitation of MSE-based selection~\cite{zhang2024integer}, we introduce a Fisher-Hessian Importance Metric that directly estimates the impact of quantization on the model loss. Starting from the quantization objective, we derive a second-order approximation of the loss, under which MSE can be viewed as a simplified case that ignores parameter importance. We further analyze the commonly used Hessian and Fisher matrices, and find that: (1) the Hessian captures inter-parameter dependencies through second-order curvature but lacks model-wise sensitivity, and (2) the Fisher reflects parameter importance but fails to model such dependencies. 
% Therefore, we derive a Fisher-weighted Hessian formulation by reweighting the Hessian-based objective with Fisher sensitivity, yielding a principled Fisher-Hessian importance metric that estimates the loss induced by different quantization formats at the channel level and enables adaptive selection between INT4 and FP4.} \liu{We evaluate our approach using LlaMA-2 and LlaMA-3 families~\cite{touvron2023llama} across perplexity and various zero-shot tasks~\cite{hendryckstest2021,boratko2018systematic,zellers2019hellaswag,clark2019boolq,bisk2020piqa}. Notably, under RTN quantization, our method can achieve a Wikitext2 Perplexity of 7.24 on LLaMA-3.1-8B model, surpassing the vanilla INT4 (8.22), FP4 (7.35), and the competitive MoFQ baseline (7.31).、
Based on this analysis, we derive a Fisher-weighted Hessian formulation that unifies both properties, yielding a principled importance metric for channel-wise format selection.
Extensive experiments on LLaMA-2 and LLaMA-3 demonstrate that FH-MFQ not only consistently outperforms single-format baselines (INT4 and FP4), 
but also surpasses existing mixed-format methods~\cite{zhang2024integer}. Moreover, FH-MFQ functions as a plug-and-play module that can be seamlessly integrated into existing quantization pipelines, yielding further performance improvements, as illustrated in Fig.~\ref{teaser}.

Our contributions are summarized as follows:
\begin{itemize}[itemsep=0pt]
\item \textbf{Format Complementarity.}
%We move beyond the binary choice of data formats and establish a unified framework that synergistically combines INT4 and FP4. By analyzing the distribution uniformity, we demonstrate that this combination can maximize the representational entropy of each bit, effectively filling the precision vacuum left by single-format quantization.
% \li{We show that single-format quantization is suboptimal under heterogeneous weight distributions, and formulate mixed-format quantization as a representation-matching problem.}
We deeply investigate and identify that INT4 and FP4 exhibit complementary strengths not only in vanilla quantization, but also under state-of-the-art quantization pipelines. Thus, this finding reveals a practical and promising opportunity to further improve the performance of state-of-the-art methods.
\item \textbf{Fisher-Hessian Importance Metric.}
% \liu{To choose between INT4 and FP4, we introduce a new format selection metric which reweighting the layer-wise Hessian-based loss approximation object by incorporating Fisher-based sensitivity. This allows us to achieve better and more stable performance.}
% \li{We propose a Fisher-weighted Hessian formulation that unifies parameter importance and inter-parameter dependencies under a second-order approximation, enabling principled channel-wise format selection.}
We introduce an importance-aware criterion by deriving a Fisher-weighted Hessian formulation which captures both parameter importance and inter-parameter dependencies, addressing the limitations of MSE-based selection. Equipped with this metric, we propose FH-MFQ, a channel-wise mixed-format quantization framework which can work as a plug-and-play solution to seamlessly incorporate into existing quantization solutions.
% \item Synergy with SOTA Methods: Our framework is designed as a "Complementary Plug-in" for state-of-the-art quantization methods like transformation-based methods \cite{ashkboos2024quarot} and weight compensation method GPTQ \cite{frantar2022gptq}, pushing the boundaries of lossless 4-bit quantization further than any single-paradigm approach.
%\item \textbf{Adaptive Mixed-Format Quantization Framework.}
% \li{We develop FH-MFQ, which adaptively selects between INT4 and FP4 at the channel level by estimating quantization-induced loss.}
%\li{We propose FH-MFQ, a channel-wise mixed-format quantization framework that adaptively selects between INT4 and FP4 based on the estimated quantization-induced loss.}

\item \textbf{Comprehensive Experiments.} 
% Experimental results across the LLaMA-2 and LLaMA-3 families show that our framework significantly reduces perplexity (PPL) on WikiText2 and enhances accuracy on sensitive zero-shot tasks.
% \li{Experiments on LLaMA-2 and LLaMA-3 show consistent improvements over single-format quantization (INT4 and FP4) and recent mixed-format methods in both perplexity and zero-shot tasks. As shown in Fig.~\ref{teaser}, our method consistently achieves lower perplexity across all models.}
Extensive experiments on LLaMA-2 and LLaMA-3 demonstrate that FH-MFQ not only outperforms single-format baselines, but also consistently improves recent mixed-format and state-of-the-art quantization methods across perplexity and zero-shot tasks.
%As shown in Fig.~\ref{teaser}, our method consistently achieves lower perplexity across all models.}
\end{itemize}

\section{Related Work}
\paragraph{Single-Format Quantization}
Quantization has been widely adopted to reduce the memory footprint and computational cost of deep neural networks. For LLMs, many works explore uniform quantization with integer data types(e.g., INT8 \cite{dettmers2022gpt3,xiao2023smoothquant}, INT4 and INT3 \cite{frantar2022gptq,chee2023quip,tseng2024quip2}, even binary \cite{dongstbllm,liarb}) to compress models. GPTQ \cite{frantar2022gptq} leverages approximate second-order information to update unquantized weights, compensating for the error incurred by quantizing each weight. AWQ \cite{lin2024awq} proposes scaling on important weight channels to minimize quantization error. Other approaches like rotation-based quantization \cite{tseng2024quip2, ashkboos2024quarot, liu2024spinquant, lin2024duquant, sunflatquant} aim to reduce outliers and make weights or activations more quantization-friendly.

\paragraph{Mixed-Precision Quantization}
Recognizing that different layers and weights have varying sensitivity to quantization, mixed-precision quantization assigns different bit-widths to different parts of the model. HAWQ \cite{Dong_2019_ICCV} uses Hessian-based metrics to guide mixed-precision allocation. For LLMs, LLM-MQ \cite{li2023llm} proposes a sensitivity-based layer-wise mixed-precision framework tailored for edge deployment. SliM-LLM \cite{huang2025slim} pushes the granularity to the group level, demonstrating that important weights exhibit structured distributions, allocating bits based on group-wise salience and incorporating salience-weighted calibration. Progressive Mixed-Precision Decoding \cite{chenprogressive} reveals that the prefill and decoding phases have different sensitivity to quantization, and proposes a phase-aware precision allocation method.

% \paragraph{Quantization Data types}

% \paragraph{Non-uniform Quantization}

 % \paragraph{Challenges in LLM Quantization}
% In low-bit scenarios, it is crucial to maximize the representational capacity of each bit. A single data type is insufficient to accommodate the diverse numerical distributions. While non-uniform quantization offers better performance, it incurs additional overhead for storing codebooks. \cite{...} explores mixing interger and floating point formats to enhance accuracy. 

% introduce quantizaion, common use methods like gptq, rotation and...,then introduce from these aspects
% \paragraph{Single data type quantization}

% % 1. introduce quantization and related paper,说明 2. compare FP4 INT4 
% \paragraph{Mix-precision Quantization}

% \paragraph{Challenges in LLM Quantization}
% review llms quantization methods and points out the limits, and say what we propose are orthogonal

% introduce mix-precision quantization 
% cite INT4&FP4 work(2):1. point out FP4 and INT4 difference 2. first introduce fp and int mix, but we have deeper evaluation and give more precise method.

\section{Motivation}
\label{sec:background}
% \red{The objective of Post-Training Quantization (PTQ) is to identify the optimal weights within a specific quantization format to minimize reconstruction loss. However, as we push toward 4-bit precision, the fundamental limitation lies in the misalignment between a fixed numerical format and the inherent heterogeneity of LLM weights.}
Large Language Model (LLM) quantization primarily consists of Quantization-Aware Training (QAT) and Post-Training Quantization (PTQ). The objective of PTQ is to identify the optimal weights within a specific quantization format for a pre-trained model, thereby minimizing the reconstruction loss of the quantized model. We focus on the PTQ scenario in this research.
\subsection{The Complementarity of FP4 and INT4}
\label{sec:complementarity}
\begin{figure}[h]
  \centering
  \includegraphics[width=0.95\textwidth]{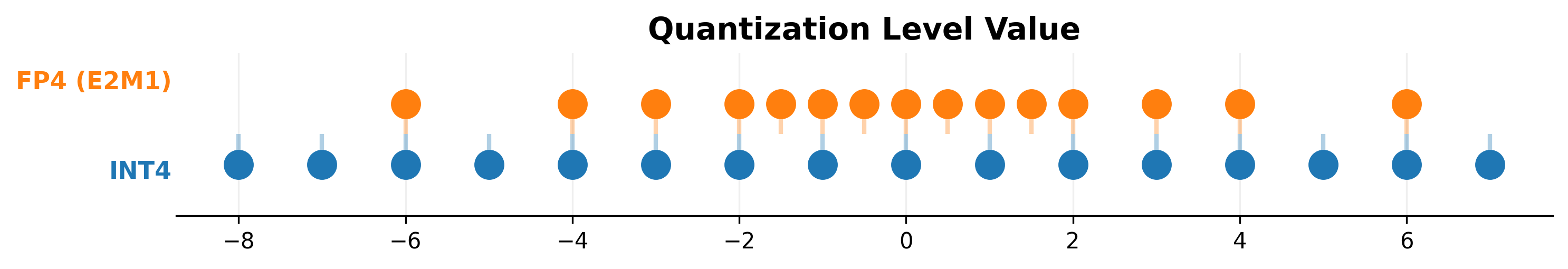}
  \caption{Comparison of quantization level distributions between FP4 (E2M1) and INT4. }%FP4’s exponential-like levels are well-suited for heavy-tailed LLM weights and outliers, while INT4 achieves better accuracy on weights regularized into a uniform distribution via structural transformations.}
  \label{fig:fp4int4}
\end{figure}

The effectiveness of quantization is highly dependent on the alignment between the numerical format and the underlying data distribution~\cite{banner2019post, xiao2023smoothquant}.
As shown in Fig.~\ref{fig:fp4int4}, FP4 and INT4 exhibit distinct quantization value distributions. 
%: FP4 is more suitable for weight distributions with a higher density in the central range than in the tails, whereas INT4 performs better on relatively uniform ones. 
FP4 adopts a non-uniform spacing that allocates higher precision near zero while preserving a wider dynamic range in the tails. This makes it particularly suitable for weight distributions with a higher density in the central range than in the tails.
%heavy-tailed weight distributions, where outliers play a significant role~\cite{xiao2023smoothquant}. 
In contrast, INT4 adopts a uniform quantization grid, which is more effective when weights are evenly distributed across the value range~\cite{banner2019post}.

% To quantify this, we evaluate the correlation between the Degree of Uniformity (a composite metric of entropy \cite{shannon1948mathematical}, Chi-square \cite{pearson1900x}, and Gini coefficient \cite{gini1912variabilita}) and the Quantization Signal-to-Noise Ratio (QSNR) \cite{darvish2023shared} in Figure \ref{fig:qsnr_vs_uniformity}.
% We observe that the relative performance of FP4 and INT4 undergoes a significant shift as the uniformity of the quantization units varies. Notably, after rotation, the performance of INT4 and FP4 exhibits a crossover, providing significant headroom for mixture-format quantization.
\begin{figure}[h]
  \centering
  % Adjusting the font size for sub-captions globally for this figure
  \captionsetup[subfigure]{font=footnotesize, labelfont=footnotesize}
  
  \begin{subfigure}{0.47\linewidth}
    \centering
    \includegraphics[width=\linewidth]{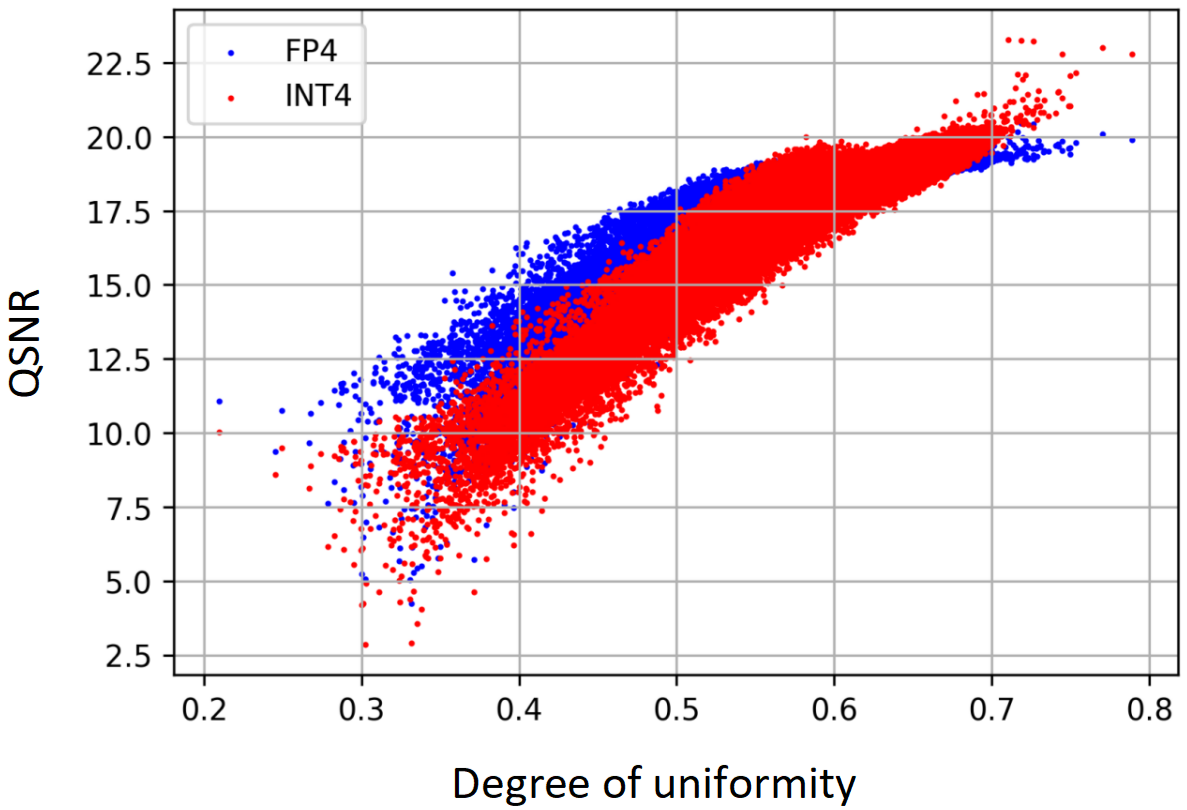}
    \caption{No transformation}
  \end{subfigure}
  \hfill 
  \begin{subfigure}{0.47\linewidth}
    \centering
    \includegraphics[width=\linewidth]{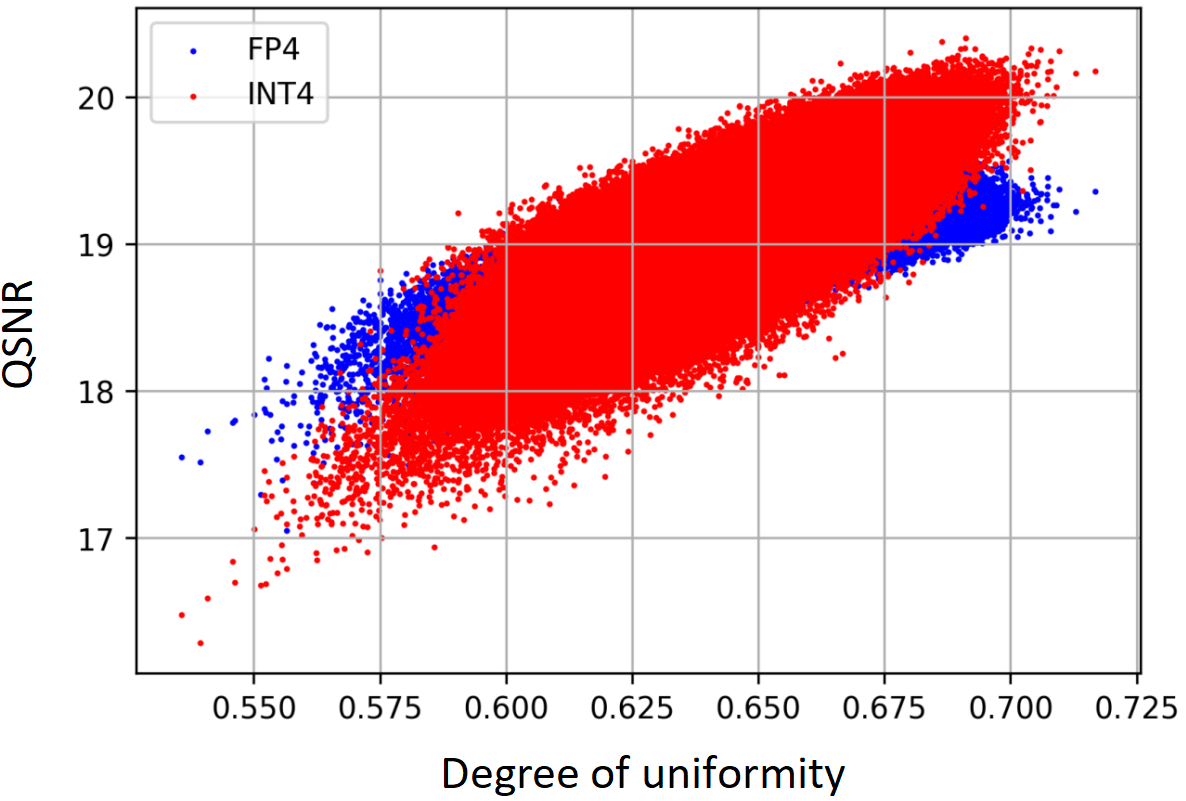}
    \caption{Under rotation}
  \end{subfigure}
  
  % \caption{Correlation between degree of uniformity and QSNR for LLaMA-3.2-3B weights under per-channel FP4 and INT4 quantization. (a) Results on original weights. (b) Results after rotation transformation.}
  \caption{Correlation between weight uniformity and Q-SNR under per-channel FP4 and INT4 quantization. 
(a) Original weights. 
% (b) After an orthogonal rotation that redistributes values across dimensions, increasing distribution uniformity without altering the overall magnitude of the weights.
(b) Weights transformed by QuaRot~\cite{ashkboos2024quarot}, which redistributes values across dimensions to increase distribution uniformity while preserving the overall scale.}
  \label{fig:qsnr_vs_uniformity}
\end{figure}

% \subsection{INT4 vs. FP4}
%li 原本的这个版本，我看不出为什么fig.2b展示的是分布变得更加均匀，因为横轴本身就是均匀，我觉得你是想说，不管是否有旋转，这种现场都存在
% To analyze this behavior, 
To understand how the underlying weight distribution influences the relative performance of INT4 and FP4, we examine the relationship between weight uniformity and quantization quality (Q-SNR~\cite{darvish2023shared}), where uniformity is computed for each channel using a composite metric of entropy~\cite{shannon1948mathematical}, Chi-square statistics~\cite{pearson1900x}, and the Gini coefficient~\cite{gini1912variabilita}, as shown in Fig.~\ref{fig:qsnr_vs_uniformity}.
We observe a consistent performance trade-off governed by weight distribution. Across both original weights (Fig.~\ref{fig:qsnr_vs_uniformity}~(a)) and rotated weights 
obtained using QuaRot~\cite{ashkboos2024quarot} (Fig.~\ref{fig:qsnr_vs_uniformity}~(b)), FP4 achieves higher Q-SNR in regions with low uniformity, while INT4 becomes superior as the distribution approaches uniformity. This motivates an adaptive format selection strategy that assigns FP4 or INT4 according to the local weight distribution.
% We observe a significant performance trade-off shift governed by weight distribution: on weights with a low degree of uniformity (Figure \ref{fig:qsnr_vs_uniformity}a), FP4 outperforms INT4 in terms of Q-SNR due to the prevalence of heavy-tailed distributions. However, as the distribution becomes more uniform (Figure \ref{fig:qsnr_vs_uniformity}b), INT4 gains a clear advantage. This superiority crossover provides the theoretical headroom for mixed-format 
% quantization. Yet, it also reveals a critical challenge: weight distributions in LLMs are rarely pure. Even after transformations, they exhibit hybrid characteristics that require a more granular selection mechanism than a simple "one-layer-one-format" decision.

\subsection{The Granularity-Sensitivity Dilemma}
\label{sec:granularity-sensitivity}
Existing mixed-format method MoFQ \cite{zhang2024integer} performs format selection at a coarse granularity (e.g., per-layer) using weight quantization error (MSE) to choose between INT4 and FP4. This design implicitly assumes that weights grouped within a layer share similar distribution characteristics and contribute equally to the model’s overall performance.
However, as observed in Sec.~\ref{sec:complementarity}, quantization effectiveness is strongly dependent on the underlying weight distribution, and the degree of uniformity varies substantially across channels. 
As a result, different channels may favor different quantization formats. A coarse-grained decision enforces a single format over heterogeneous channels, leading to an intrinsic mismatch: it cannot simultaneously accommodate both uniform and non-uniform distributions within the same group.

A natural remedy is to move toward finer-grained format selection, which has been shown to improve quantization performance in mix-precision quantization~\cite{li2023llm,huang2025slim}. However, such fine-grained strategies remain underexplored in mixed-format quantization. Simply moving towards a finer-grained format using channel MSE as the selection criterion largely relies on local error, which is misaligned with the model objective and fails to capture the varying importance of different weights.
% \li{However, such approaches typically rely on local reconstruction error (e.g., MSE) as the selection criterion, which is misaligned with the model objective and fails to capture the varying importance of different} \liu{weights}. 

% However, simply moving towards finer-grained format using tensor MSE or layer output MSE mentioned in MoFQ \cite{zhang2024integer} as the selection criterion rely on local error,
To address this limitation, the selection criterion must instead reflect the global impact of quantization on the model loss at the channel level. 
This observation points to the need for an importance-aware metric that captures channel-wise sensitivity.

\section{Methodology}
\label{sec:method}
\subsection{Mixed Format Quantization Framework}

Building upon these motivations, we propose a mixed-format quantization framework called Fisher-Hessian Based Mixed-Format Quantization (FH-MFQ), 
which performs channel-wise format selection between FP4 and INT4.
%which adaptively assigns the FP or INT format to each quantization unit to maximize the model quantization performance. 

To address the granularity mismatch identified in Sec.~\ref{sec:granularity-sensitivity}, we adopt channel-wise quantization as the basic unit, enabling fine-grained format selection within each layer without modifying the model architecture. 
At the core of our framework is an importance-aware metric that captures the impact of quantization on the model loss. We instantiate this metric using a Fisher-Hessian formulation, enabling principled evaluation of different formats at the channel level.

Given this metric, FH-MFQ operates as follows. 
(1) \textbf{Linear-layerwise Processing.} For each linear layer, we quantize the weights into FP4 and INT4 to obtain candidate weights $W_{\text{FP4}}$ and $W_{\text{INT4}}$. 
(2) \textbf{Channel-wise Loss Evaluation.} We compute the corresponding channel-wise importance metric values. 
(3) \textbf{Optimal Format Selection.} We select the format that minimizes the estimated loss for each channel. 
Mixed-format assignments are represented using a binary mask per layer, indicating the format of each channel. 
During inference, weights are reconstructed accordingly, incurring negligible overhead in practice.

\subsection{Fisher-Hessian Importance Metric} %importance 
The objective of quantization is to minimize the resulting change in the model loss. 
Let $W$ denote the original weights and $W_q$ the quantized weights. Quantization can be viewed as a perturbation $\Delta W = W_q - W$, and the corresponding loss change is given by:
\begin{equation}
\begin{aligned}
    \Delta \mathcal{L}&=\mathcal{L}(W_q)-\mathcal{L}(W). 
\end{aligned}
\label{eq:loss change}
\end{equation}
The above loss can be approximated using a second-order  Taylor series \cite{lecun1989optimal}:
\begin{equation}
\begin{aligned}
    \Delta \mathcal{L}\approx \nabla\mathcal{L}(W)^T(W_q-W)+ \frac{1}{2}(W_q-W)^TH(W_q-W), 
\end{aligned}
\label{eq:taylor}
\end{equation}
 where the first-order gradient term becomes negligible under the assumption that the model has reached convergence, leaving the second-order term as the dominant factor in determining the reconstruction error:
\begin{equation}
\begin{aligned}
    \Delta \mathcal{L} \approx \frac{1}{2}(W_q - W)^T H (W_q - W), 
\end{aligned}
\label{eq:2ndtaylor}
\end{equation}
where $H$ is the Hessian matrix. This formulation shows that quantization sensitivity depends on both the magnitude of the perturbation and the curvature of the loss landscape.

\paragraph{Relation to MSE.}
The tensor MSE objective used in the previous work \cite{zhang2024integer} can be interpreted as a special case of the above formulation. When the curvature is approximated as an identity matrix, i.e., $H \approx I$, the loss can be reduced as follows:
\begin{equation}
\begin{aligned}
\Delta \mathcal{L} \approx \|W_q - W\|^2.
\end{aligned}
\label{eq:mse}
\end{equation}
In this case, the curvature information of the loss landscape is discarded, and all perturbation directions are treated equally.
Consequently, the MSE objective evaluates quantization error solely based on the magnitude of perturbations, ignoring both inter-parameter dependencies (due to the absence of cross terms) and the varying importance of parameters.

Therefore, minimizing MSE does not necessarily correspond to minimizing the true loss change. This limitation is particularly pronounced in channel-wise format selection, where different channels exhibit varying sensitivities to perturbations, potentially leading to suboptimal decisions.

\paragraph{Hessian-based formulation.}
A more refined approximation incorporates curvature information through the Hessian matrix. In practice, directly computing the full Hessian is intractable, and it is commonly approximated via a layer-wise reconstruction objective:
\begin{equation}
\Delta \mathcal{L} = \|XW - XW_q\|^2=\|X\Delta W\|^2 = \Delta W^T X^T X \Delta W,
\end{equation}
where $X$ denotes the input activations of the layer and $\Delta W$ denotes the quantization error.

By comparing with the quadratic form $\Delta \mathcal{L} \approx \Delta W^T H \Delta W$, the Hessian is approximated as:
\begin{equation}
H = 2X^T X.
\label{eq:hessian}
\end{equation}

Unlike MSE, this formulation introduces cross terms through the non-diagonal structure of $H$, implying that the loss depends on interactions between perturbations rather than their independent magnitudes.
However, since this formulation originates from a layer-wise
output MSE reconstruction objective, where all parameters are weighted equally, regardless of their impact on the final model loss. As a result, it does not incorporate task-specific sensitivity.

\paragraph{Fisher-based formulation.}
Other existing works approximate the curvature using the Fisher Information Matrix (FIM)~\cite{hassibi1992second, kim2023squeezellm}. The full Fisher matrix is defined as the expected outer product of gradients over the calibration dataset $\mathcal{D}$:
\begin{equation}
F = \frac{1}{|\mathcal{D}|} \sum_{d \in \mathcal{D}} \mathbf{g}_d \mathbf{g}_d^T,
\end{equation}
where $\mathbf{g}_d = \nabla_W \mathcal{L}(W; x_d)$ denotes the gradient for sample $d$.

In practice, given the prohibitive size of the full Fisher matrix, a diagonal approximation is adopted:
\begin{equation}
f = \text{diag}(F) = \frac{1}{|\mathcal{D}|} \sum_{d \in \mathcal{D}} \mathbf{g}_d^2,
\label{eq:fisher}
\end{equation}
which retains only parameter-wise sensitivity.

Compared to the Hessian-based formulation, this approximation assigns an importance weight to each parameter according to its contribution to the loss. This importance is derived from the sensitivity information contained in FIM. 
However, since it discards off-diagonal terms, it evaluates perturbations independently and ignores interactions between parameters.

\paragraph{Unified formulation}
Based on the second-order approximation in Eq.~(\ref{eq:2ndtaylor}), the quantization sensitivity for the $i$-th channel can be expressed as:
\begin{equation}
\mathcal{M}_i \approx \Delta W_i^T H \Delta W_i.
\end{equation}

Existing approaches approximate this objective in different ways. A Hessian-based approximation corresponds to:
\begin{equation}
\mathcal{M}_{H_i} = \Delta W_i^T H \Delta W_i,
\end{equation}
while a Fisher-based approximation yields:
\begin{equation}
\mathcal{M}_{F_i} = \Delta W_i^T \text{diag}(f_i) \Delta W_i,
\end{equation}
where $f_i$ denotes the diagonal of the Fisher information matrix corresponding to the parameters of the $i$-th channel.

These two formulations reveal a fundamental trade-off in approximating the objective in Eq.~(\ref{eq:taylor}). The Hessian-based metric captures inter-parameter dependencies through $H$, but assumes uniform importance across parameters towards model output loss. In contrast, the Fisher-based metric captures parameter sensitivity via $f_i$, but evaluates perturbations independently due to its diagonal form. As a result, both correspond to partial simplifications of the original objective, failing to simultaneously model structural dependencies and parameter sensitivity.

To address this limitation, it is necessary to incorporate both sensitivity and structural dependencies into a unified formulation. We achieve this by reweighting the perturbation with Fisher-based sensitivity, resulting in:
\begin{equation}
\mathcal{M}_i = \big((\Delta W_i \odot f_i^{\frac{\alpha}{2}})\big)^T H \big((\Delta W_i \odot f_i^{\frac{\alpha}{2}})\big).
\label{eq:fh_metric}
\end{equation}

The hyperparameter $\alpha$ controls the trade-off between structural dependency and parameter sensitivity. When $\alpha = 0$, the formulation reduces to the Hessian-based metric. As $\alpha$ increases, the metric becomes increasingly biased towards preserving parameters with higher sensitivity.

This unified formulation effectively bridges the gap between local reconstruction fidelity and global task sensitivity, providing a principled criterion for channel-wise format selection.

\subsection{Algorithm}
The overall pipeline of FH-MFQ is shown in Alg.~\ref{alg:1}. While the algorithm is presented with per-channel iterations for clarity, the actual implementation is fully tensorized.
% \begin{algorithm}[h]
% \caption{Fisher-Hessian Based Mixed-Format Quantization}\label{alg:1}
% \SetKwInOut{Input}{Input}\SetKwInOut{Output}{Output}
% \Input{Weight tensor $W$, Fisher $f$ ,Hessian $H$}
% \Output{Quantized Weights with mixed INT4/FP4 format, Mask}

% $W_{FP4} \leftarrow \text{Quantize}(W, \text{FP4})$\;
% $W_{INT4} \leftarrow \text{Quantize}(W, \text{INT4})$\;

% $\mathcal{L}_{FP4} \leftarrow \text{ComputeWeightedLoss}($$H$$, $$f$$, W, W_{FP4})$\;
% $\mathcal{L}_{INT4} \leftarrow \text{ComputeWeightedLoss}($$H$$, $$f$$, W, W_{INT4})$\;

% $Mask \leftarrow (\mathcal{L}_{INT4} < \mathcal{L}_{FP4})$;\tcp{channel-wise selection}
% $W_{mixed} \leftarrow Mask \cdot W_{INT4} + (1 - Mask) \cdot W_{FP4}$\;
% $W \leftarrow W_{mixed}$\;
% \end{algorithm}

\begin{algorithm}[t]
\SetKwInput{KwInput}{Input}
\SetKwInput{KwOutput}{Return}
\DontPrintSemicolon
\SetAlgoLined

\caption{Channel-wise Fisher-Hessian Format Selection}
\label{alg:1}

\KwInput{Weights $W$, calibration data $\mathcal{D}$, scaling exponent $\alpha$}
\KwOutput{Mixed-format weights $W_{\mathrm{mixed}}$ and mask $M$}

Estimate Hessian approximation $H$ from layer inputs using Eq.~(\ref{eq:hessian})\;
Estimate Fisher diagonal $f$ from calibration gradients using Eq.~(\ref{eq:fisher})\;

Quantize $W$ into $W_{\mathrm{FP4}}$ and $W_{\mathrm{INT4}}$\;

\For{each channel $i$}{
    Compute $\Delta W_i^{\mathrm{FP4}} = W_{\mathrm{FP4},i}-W_i$\;
    Compute $\Delta W_i^{\mathrm{INT4}} = W_{\mathrm{INT4},i}-W_i$\;

    Combine $H$ and $f_i$ to compute $\mathcal{M}_i^{\mathrm{FP4}}$ using Eq.~(\ref{eq:fh_metric})\;
    Combine $H$ and $f_i$ to compute $\mathcal{M}_i^{\mathrm{INT4}}$ using Eq.~(\ref{eq:fh_metric})\;

    $M_i \gets \mathbb{I}(\mathcal{M}_i^{\mathrm{INT4}} < \mathcal{M}_i^{\mathrm{FP4}})$\;
}

Construct $W_{\mathrm{mixed}} = M \odot W_{\mathrm{INT4}} + (1-M)\odot W_{\mathrm{FP4}}$\;

\KwOutput{$W_{\mathrm{mixed}}$, $M$}
\end{algorithm}

\section{Experiments}
\label{sec:experiment}
\subsection{Experimental Settings}
\label{sec:experiment_setting}
\textbf{\noindent Models and Evaluation.} 
We evaluate the proposed method on the LLaMA-2 and LLaMA-3 families~\cite{touvron2023llama2,llama3herd2024}, including models of different scales to ensure generality. 
Unless otherwise specified, we report results on LLaMA-3.1-8B as a representative setting.

We adopt perplexity (PPL) on WikiText2 as the primary evaluation metric, as it is a standard and reliable measure of language modeling performance. 
To further assess generalization, we evaluate the quantized models on standard zero-shot tasks, each using its corresponding benchmark dataset, including MMLU~\cite{hendryckstest2021}, ARC-C~\cite{boratko2018systematic}, HellaSwag~\cite{zellers2019hellaswag}, BoolQ~\cite{clark2019boolq}, and PIQA~\cite{bisk2020piqa}.

\textbf{\noindent Implementation details.} 
We evaluate our Fisher-Hessian Based Mixed-Format Quantization under weight-only settings with per-channel granularity. 
For calibration, we use 128 sequences from the Pile (uncopyrighted) dataset~\cite{gao2020pile}, each containing 2048 tokens, to estimate the Fisher information, aiming to avoid overfitting to any specific downstream domain. 
To compute the Hessian approximation, we additionally sample 128 sequences from the WikiText2 dataset~\cite{merity2016pointer}, each with 2048 tokens. We set the balancing hyperparameter $\alpha$ to 0.5. 
All experiments are conducted on RTX 4090 GPUs.

% 这里需要分两层意思写，首先是证明框架的优越性，对比单精度，和mofq；其次是，证明方法可以即插即用到现有量化方法
\textbf{\noindent Baseline.} 
We consider both format-level and pipeline-level baselines. 
For format-level comparison, we include uniform INT4 and non-uniform FP4 as fundamental baselines. We also include the layer-wise mixed-format method MoFQ~\cite{zhang2024integer} under RTN for comparison.
To evaluate the plug-and-play capability of our method, we further compare against strong quantization pipelines, including GPTQ~\cite{frantar2022gptq} and QuaRot~\cite{ashkboos2024quarot}. For QuaRot, we follow the standard setup and combine it with GPTQ to form a strong baseline.
For fair comparison, all methods are evaluated under the same calibration data and quantization configurations.

\subsection{Experimental Results} 
\label{sec:results}
% We first present an overall comparison between the proposed mixed quantization method and standard INT4 and FP4 baselines.In Table \ref{tab:ppl_results}, we use four models and two different transformation senerios to show our method performance in terms of perplexity. 特别的，我们对比了我们的Our Fisher-Hessian Importance Metric与优化前的Hessian-only and fisher-only 的情况。  the proposed method outperforms both INT4 and FP4 across nearly all configurations, demonstrating improved preservation of the original model distribution after quantization.
% \paragraph{Compared with Baseline Methods}

\textbf{\noindent Comparison with Format-Level Baselines.} 
% Table \ref{tab:compare} presents the quantization results along with baseline methods, using LLaMA-3.1-8B as the primary example. We compare our results with GPTQ \cite{frantar2022gptq}, MoFQ \cite{zhang2024integer}, and QuaRot \cite{ashkboos2024quarot} under the W4A16 setting. The table reports performance on several zero-shot tasks, and the results demonstrate that our method achieves improvements over the baseline methods, with particularly stable performance on the Wikitext2 dataset.}
Tab.~\ref{tab:comparison} reports the evaluation results on LLaMA-3.1-8B under the W4A16 setting using RTN quantization. 
We compare FH-MFQ with single-format baselines (INT4 and FP4) and the layer-wise mixed-format method MoFQ~\cite{zhang2024integer}.

As shown in Tab.~\ref{tab:comparison}, FH-MFQ consistently outperforms INT4, FP4, and MoFQ across all evaluation metrics. 
In particular, it reduces perplexity from 7.35 (MoFQ) to 7.24, while improving MMLU from 56.52 to 58.87, indicating consistent gains in both language modeling and downstream tasks. 
Compared to MoFQ, our method achieves further improvements, highlighting the advantage of fine-grained, importance-aware format selection.
% Meanwhile, MoFQ exhibits performance close to FP4 in this setting, suggesting that layer-wise selection may be insufficient to fully exploit the complementary properties of INT4 and FP4. %实验中观察到MoFQ倾向于为大部分层选择FP4,在Llama-3.1-8B的实验中甚至为所有层选择了FP4
Meanwhile, in this experiment, we observe that MoFQ chose the FP4 format for all linear layers, suggesting that layer-wise selection may be insufficient to fully exploit the complementary properties of INT4 and FP4. 
In contrast, our channel-wise strategy enables more effective adaptation to weight distribution heterogeneity.
% \begin{table*}[ht]
% \centering
% \caption{Evaluation results on LLaMA-3.1-8B under W4A16 settings.}
% \label{tab:compare}
% \resizebox{\textwidth}{!}{
% \begin{tabular}{l cccccc}
% \toprule
% Method & PPL-Wiki2 $\downarrow$ 
% & ARC-C $\uparrow$   & MMLU $\uparrow$ & BoolQ $\uparrow$ & PiQA $\uparrow$& HellaS $\uparrow$\\
% \midrule
% FP16 &6.24&	51.36	&	63.41	&81.96&	80.03	&59.97\\
% \midrule
% INT4-RTN	&8.22&	42.32&		55.97	&74.50&	77.97&	55.42\\
% INT4-GPTQ	&7.14&	45.39&		56.73&	72.20&	78.45&	52.92\\
% MoFQ	&7.35&	47.18&		56.52&	77.58&	79.16& 57.97\\	
% \textbf{FH-MFQ+GPTQ}	&6.87	&46.84&		57.4&	79.79	&79.11	&57.18\\
% QuaRot+GPTQ	&6.62&	50.17	&	60.85&	81.13&	79.00	&\textbf{59.01}\\

% % INT4-QuaRot &7.60 &  \\
% % FH-MFQ+QuaRot& 7.31& \\
% \textbf{FH-MFQ+QuaRot+GPTQ}	&\textbf{6.6}&	\textbf{51.37}	&	\textbf{61.74}	&\textbf{81.59}	&\textbf{79.65}&	58.71\\

% \bottomrule
% \end{tabular}
% }
% \end{table*}
\begin{table*}[t]
\centering
\small
\label{tab:compare}
% \resizebox{\textwidth}{!}{
\begin{tabular}{l|cccccc}
\toprule
\textbf{Method} & \textbf{PPL}~$\downarrow$ 
& \textbf{ARC-C}~(\%)$\uparrow$   & \textbf{MMLU}~(\%)$\uparrow$ & \textbf{BoolQ}~(\%)$\uparrow$ & \textbf{PiQA}~(\%)$\uparrow$& \textbf{HellaS}~(\%)$\uparrow$\\
\midrule
FP16 &6.24&	51.36	&	63.41	&81.96&	80.03	&59.97\\
\midrule
INT4	&8.22&	42.32&		55.97	&74.50&	77.97&	55.42\\
FP4	    &7.35&	47.18&		56.52&	77.58&	79.16& 57.97\\
MoFQ	&7.35&	47.18&		56.52&	77.58&	79.16& 57.97\\	
\textbf{FH-MFQ}	&\textbf{7.24}&	\textbf{47.27}&		\textbf{58.87}&	\textbf{78.81} &\textbf{ 79.22} & \textbf{58.10}\\
\bottomrule
\end{tabular}
\caption{Evaluation results on LLaMA-3.1-8B under W4A16 with RTN. \textbf{Bold} indicates the best result in each column.}
% }
\label{tab:comparison}
\end{table*}

\textbf{\noindent Plug-and-Play Improvements over Existing Pipelines.} 
We further evaluate FH-MFQ as a plug-and-play module that enhances existing quantization methods by integrating it into the GPTQ~\cite{frantar2022gptq} pipeline. 
We report results under both standard and rotation-based settings, where the rotation is performed using QuaRot~\cite{ashkboos2024quarot}. 
As shown in Tab.~\ref{tab:plug-and-play}, FH-MFQ consistently improves the performance of GPTQ across both perplexity and downstream tasks.

In particular, FH-MFQ reduces perplexity from 7.14 to 6.87 without rotation, and from 6.62 to 6.60 with QuaRot, while also improving downstream performance such as ARC-C and MMLU. 
More importantly, these improvements persist even when combined with QuaRot, indicating that FH-MFQ provides gains that are orthogonal to distribution transformation.
%even under strong preprocessing.}

We further observe that FH-MFQ achieves larger gains over INT4 than FP4 (e.g., +2.21 vs. +0.67 on MMLU without rotation), while still consistently improving over FP4. 
This suggests that FH-MFQ effectively exploits the complementary properties of INT4 and FP4, and refines quantization performance through fine-grained, channel-wise format selection.

% \begin{table*}[ht]
% \centering
% \caption{Evaluation results on LLaMA-3.1-8B under GPTQ. }
% \label{tab:gptq_results}
% % \resizebox{\textwidth}{!}{
% \small
% \begin{tabular}{lcccccc}
% \toprule
% \multirow{2}{*}{Method} & \multicolumn{2}{c}{PPL-Wiki2 $\downarrow$} 
% & \multicolumn{2}{c}{ARC-C $\uparrow$}  & \multicolumn{2}{c}{MMLU $\uparrow$} \\
% \cmidrule(lr){2-3} \cmidrule(lr){4-5} \cmidrule(lr){6-7} 
% & w/o rot & w/ rot & w/o rot & w/ rot & w/o rot & w/ rot \\
% \midrule
% % FP16 & \multicolumn{2}{c|}{6.24} & \multicolumn{2}{c|}{-} & \multicolumn{2}{c|}{-} & \multicolumn{2}{c}{-} \
% % \midrule
% INT4 & 7.14 & 6.62 & 46.76 & 50.17 & 55.19 & 60.85 \\
% FP4 & 7.01 & 6.62 & 45.39 &49.74  & 56.73 & 59.42 \\
% \textbf{FH-MFQ} & \textbf{6.87}& \textbf{6.60}& \textbf{46.84}&	\textbf{51.37}&	\textbf{57.40}	&\textbf{61.74}\\
% \bottomrule
% \end{tabular}
% % }
% \end{table*}
\begin{table*}[t]
\centering
\label{tab:gptq_results}
% \resizebox{\textwidth}{!}{
\small
\begin{tabular}{l|cccccc}
\toprule
\multirow{2}{*}{\textbf{Method}} & \multicolumn{2}{c}{\textbf{PPL} ~$\downarrow$} 
& \multicolumn{2}{c}{\textbf{ARC-C}~(\%)$\uparrow$}  & \multicolumn{2}{c}{\textbf{MMLU}~(\%)$\uparrow$} \\
\cmidrule(lr){2-3} \cmidrule(lr){4-5} \cmidrule(lr){6-7} 
& \textbf{w/o Rot.} & \textbf{w/ Rot.} & \textbf{w/o Rot.} & \textbf{w/ Rot.} & \textbf{w/o Rot.} & \textbf{w/ Rot.} \\
\midrule
% FP16 & \multicolumn{2}{c|}{6.24} & \multicolumn{2}{c|}{-} & \multicolumn{2}{c|}{-} & \multicolumn{2}{c}{-} \
% \midrule
INT4 & 7.14 & 6.62 & 46.76 & 50.17 & 55.19 & 60.85 \\
FP4 & 7.01 & 6.62 & 45.39 &49.74  & 56.73 & 59.42 \\
\textbf{FH-MFQ} & \textbf{6.87}& \textbf{6.60}& \textbf{46.84}&	\textbf{51.37}&	\textbf{57.40}	&\textbf{61.74}\\ \midrule
Gain vs. INT4 & 0.27& 0.02 & 0.08 & 1.20 &2.21	&0.89 \\ 
Gain vs. FP4 & 0.14 & 0.02 &1.45&1.63&	0.67	&2.32 \\

\bottomrule
\end{tabular}
\caption{Evaluation results on LLaMA-3.1-8B under GPTQ. \textbf{Bold} indicates the best result in each column. Rot.\ denotes weights transformed by QuaRot~\cite{ashkboos2024quarot}.}
% }
\label{tab:plug-and-play}
\end{table*}

% \paragraph{Results on Different Size Models}
% We then present an overall comparison between our proposed Fisher-Hessian Based Mixed-Format Quantization under RTN and the standard INT4/FP4 baselines. In Table \ref{tab:main_results}, we evaluated four models under two distinct transformation scenarios (with and without orthogonal rotations) to demonstrate the robustness of our method in terms of perplexity and zero-shot task accuracy. 
\textbf{\noindent Generalization Across Model Scales.} 
We further evaluate the generality of FH-MFQ across models of different scales. As shown in Tab.~\ref{tab:generalization_results}, we compare our method with single-format baselines (INT4 and FP4) and the mixed-format method MoFQ under RTN across multiple LLaMA models, considering both standard and rotation-based settings using QuaRot~\cite{ashkboos2024quarot}.

\begin{table*}[t]
\centering

% --- Subtable (a) Perplexity ---
\centering
% \resizebox{\textwidth}{!}{
\small
\begin{tabular}{l|ccccccccc}
\toprule
\multirow{2}{*}{\textbf{Method}} 
& \multicolumn{2}{c}{\textbf{LLaMA-3.2-1B}} 
& \multicolumn{2}{c}{\textbf{LLaMA-3.2-3B}} 
% & \multicolumn{2}{c}{LLaMA-3.1-8B} 
& \multicolumn{2}{c}{\textbf{LLaMA-2-7B}}
& \multicolumn{2}{c}{\textbf{LLaMA-2-13B}} \\
\cmidrule(lr){2-3} \cmidrule(lr){4-5} \cmidrule(lr){6-7} \cmidrule(lr){8-9} 
& \textbf{w/o Rot.} & \textbf{w/ Rot.} 
& \textbf{w/o Rot.} & \textbf{w/ Rot.} 
& \textbf{w/o Rot.} 
% & w/ Rot. 
% & w/o Rot. 
& \textbf{w/ Rot.} & \textbf{w/o Rot.} & \textbf{w/ Rot.}\\
\midrule
FP16 &\multicolumn{2}{c}{9.76} & \multicolumn{2}{c}{7.81}  &\multicolumn{2}{c}{5.47} &\multicolumn{2}{c}{4.88} \\
\midrule
INT4-RTN & 15.09 & 13.57 & 15.98 & 10.06  & 7.03 & 6.94 & 6.29 & 5.50 \\
FP4-RTN & \textbf{12.14} & 13.51 & 9.18 & 9.99  & 5.90 & 6.51 & 5.24 & 5.55 \\
MoFQ & \textbf{12.14} & 13.57 & 9.18 & 10.06  & 5.90 & 6.76 & 5.27 & 5.49 \\
\textbf{FH-MFQ} & 12.16 & \textbf{12.38} & \textbf{9.13} & \textbf{9.52}  & \textbf{5.90} & \textbf{6.37} & \textbf{5.23} & \textbf{5.37} \\
\bottomrule
\end{tabular}
% }
\caption{Perplexity on WikiText2 (PPL) across LLaMA models under W4A16 with RTN. Results are reported with and without rotation (QuaRot~\cite{ashkboos2024quarot}). \textbf{Bold} indicates the best result in each column.}
\label{tab:generalization_results}

\end{table*}

FH-MFQ consistently achieves lower perplexity than INT4, FP4, and MoFQ across all model scales, demonstrating the scalability of the proposed method. 
Notably, the improvements persist under both standard and rotation-based settings, indicating that FH-MFQ is robust to distribution transformations. These results suggest that the effectiveness of FH-MFQ is not limited to a specific model size, but generalizes well across different model scales.

% \begin{wraptable}{r}{0.4\linewidth}
% \vspace{-20pt}
% \small
% \centering
% \begin{tabular}{c|ccc}
% \toprule
% \textbf{Method}        & \textbf{BS=16} & \textbf{BS=32} & \textbf{BS=128} \\
% \midrule
% NVFP4   & 7.48  & 7.00  & 6.81 \\
% FH-MFQ  & \textbf{6.56}  & \textbf{6.66}  & \textbf{6.80} \\
% \bottomrule
% \end{tabular}
% \vspace{-6pt}
% \caption{Perplexity~($\downarrow$) under FP4 variants and blockwise quantization. BS denotes block size. \textbf{Bold} indicates the best result in each column.}
% \label{tab:block}
% \vspace{-9pt}
% \end{wraptable}

\begin{wraptable}{r}{0.4\linewidth}
\vspace{-23pt}
\small
\centering
\setlength{\tabcolsep}{3.5pt}
\begin{tabular}{c|ccc}
\toprule
\multirow{2}{*}{\textbf{Format}}        & \textbf{NVFP4} & \textbf{MXFP4} & \textbf{FP4} \\
&BS=16&BS=32&BS=128\\
\midrule
FP4-variant  & 7.48  & 7.00  & 6.81 \\
FH-MFQ  & \textbf{6.56}  & \textbf{6.66}  & \textbf{6.80} \\
\bottomrule
\end{tabular}
\vspace{-6pt}
\caption{Perplexity~($\downarrow$) under FP4 variants and blockwise quantization. BS denotes block size. \textbf{Bold} indicates the best result in each column.}
\label{tab:block}
\vspace{-13pt}
\end{wraptable}

\textbf{\noindent Extending to FP4 Variants and Blockwise Quantization.} 
Given the growing adoption of FP4 variants such as NVFP4 and MXFP4, we further evaluate FH-MFQ under these formats as well as blockwise quantization with different block sizes. 
As shown in Tab.~\ref{tab:block}, FH-MFQ consistently achieves better perplexity across all settings. 
This demonstrates that our method generalizes well to practical, hardware-friendly quantization configurations.
% \begin{table*}[htbp]
%   \centering
%   \caption{Comparison of Perplexity (PPL) on LLaMA-3.1-8B for different formats and blocksizes.}
%   \label{tab:quantization_ppl}
%   \begin{tabular}{l cc c cc c cc}
%     \toprule
%     \multirow{2}{*}{Method} & \multicolumn{2}{c}{Blocksize=16} & & \multicolumn{2}{c}{Blocksize=32} & & \multicolumn{2}{c}{Blocksize=128} \\
%     \cmidrule{2-3} \cmidrule{5-6} \cmidrule{8-9}
%     & format & PPL & & format & PPL & & format & PPL \\
%     \midrule
%     \multirow{2}{*}{Single type}  & INT4 & 6.62 & & INT4 & 6.74 & & INT4 &  7.16 \\
%     & NVFP4 & 7.48 & & MXFP4 & 7.00 & & FP4 & 6.81 \\
%     \textbf{FH-MFQ} & Mix & \textbf{6.56} & & Mix & \textbf{6.66} & & Mix & \textbf{6.8} \\
%     \bottomrule
%   \end{tabular}
% \end{table*}

\textbf{\noindent Computational Overhead.}
FH-MFQ is applied as a one-time offline process prior to inference and therefore introduces no additional cost during model execution. 
% In practice, mixed-format execution may incur minor kernel scheduling overhead, which can be mitigated by grouping channels with the same format. 
% We leave further hardware-aware optimization as future work.

% The mixed-format approach yields significant improvements over single-format baselines in terms of WikiText2 perplexity (PPL). Meanwhile, on zero-shot benchmarks, our method achieves higher accuracy than single-format baselines, indicating that the gains in language modeling quality do not come at the expense of downstream performance.
\subsection{Ablation Studies}
\label{sec.ablation}
\textbf{\noindent{Effect of the Fisher-Hessian Metric.}}
To evaluate the effectiveness of the proposed Fisher-Hessian metric, we compare it with several variants, including a channel-wise MSE-based metric, a Fisher-only metric, and a Hessian-only metric. 
Here, the MSE metric corresponds to applying the standard MSE criterion to each channel independently.

As shown in Tab.~\ref{tab:fh}, the MSE-based metric leads to inferior performance compared to the proposed FH metric, indicating that treating all parameters uniformly is insufficient for accurate format selection. 
For example, FH achieves lower perplexity than MSE (7.24 vs. 7.46) while also improving downstream accuracy (e.g., MMLU). 
While some variants may achieve competitive performance on individual metrics, their results are less consistent across tasks. 
In contrast, the FH metric provides more stable and balanced performance by jointly capturing parameter importance and structural~dependencies.

\begin{table*}[t]
\centering
\small
\label{tab:abl2}
% \resizebox{\textwidth}{!}{
\begin{tabular}{l|cccccc}
\toprule
\multirow{2}{*}{\textbf{Method}} 
& \multicolumn{2}{c}{\textbf{PPL}~$\downarrow$} 
& \multicolumn{2}{c}{\textbf{ARC-C}~(\%)$\uparrow$} 
% & \multicolumn{2}{c}{MathQA $\uparrow$} 
& \multicolumn{2}{c}{\textbf{MMLU}~(\%)$\uparrow$} \\
\cmidrule(lr){2-3} \cmidrule(lr){4-5} \cmidrule(lr){6-7} 
& \textbf{w/o Rot.} & \textbf{w/ Rot.} 
& \textbf{w/o Rot.} & \textbf{w/ Rot.}  
& \textbf{w/o Rot.} & \textbf{w/ Rot.}   \\
\midrule
INT4  & 8.22 & 7.60 & 42.32 & 47.18  & 55.97 & 57.40 \\
FP4  & 7.35 & 7.70 & 47.18 & 42.92  & 56.52 & 56.34 \\
\midrule
MSE~\cite{zhang2024integer}&	7.46	&7.59&	45.05	&45.99	&58.36	&56.28\\

Fisher-only& 7.24 & 7.52 &\textbf{47.70}& 45.73& 58.57&56.89 \\
Hessian-only  & \textbf{7.21} & 7.34 & 46.33 & 45.14  & 57.89 & 58.18 \\
\textbf{FH Metric}    & 7.24 & \textbf{7.31} & 47.27 & \textbf{47.44} & \textbf{58.87} & \textbf{58.38} \\

\bottomrule
\end{tabular}
\caption{Evaluation results on LLaMA-3.1-8B comparing different metrics under W4A16 with RTN.}
\label{tab:fh}
% }
\end{table*}

\textbf{\noindent{Effect of the Balancing Coefficient $\alpha$.}}
We analyze the effect of the balancing coefficient $\alpha$ in the Fisher-Hessian metric. 
As shown in Tab.~\ref{tab:coefficient}, $\alpha$ controls the trade-off between modeling structural dependencies (Hessian) and parameter importance (Fisher).

The results show that performance remains stable across a wide range of $\alpha \in [0,1]$, with strong performance around $\alpha=0.5$. 
In particular, $\alpha=0.5$ consistently achieves the best or near-best performance across both perplexity and downstream tasks, indicating a well-balanced integration of the two components. 
In contrast, extreme values such as $\alpha=0$ or $\alpha=1$ lead to slightly degraded or less consistent results, suggesting that relying solely on either structural dependencies or parameter importance is insufficient. This stability indicates that the proposed metric is robust to the choice of $\alpha$ and does not require careful tuning.

\begin{table*}[t]
\centering
\small
\label{tab:abl2}
% \resizebox{\textwidth}{!}{
\begin{tabular}{l|cccccc}
\toprule
\multirow{2}{*}{\textbf{$\alpha$}} 
& \multicolumn{2}{c}{\textbf{PPL}~$\downarrow$} 
& \multicolumn{2}{c}{\textbf{ARC-C}~(\%)$\uparrow$} 
% & \multicolumn{2}{c}{MathQA $\uparrow$} 
& \multicolumn{2}{c}{\textbf{MMLU}~(\%)$\uparrow$} \\
\cmidrule(lr){2-3} \cmidrule(lr){4-5} \cmidrule(lr){6-7} 
& \textbf{w/o Rot.} & \textbf{w/ Rot.} 
& \textbf{w/o Rot.} & \textbf{w/ Rot.}  
& \textbf{w/o Rot.} & \textbf{w/ Rot.}   \\
\midrule
$0.0$    & \textbf{7.21} & 7.34 & 46.33 & 45.14  & 57.89 & 58.18 \\
$0.25$   & 7.23 & 7.33 & 47.01 & 46.25  & 57.97 & 58.42 \\
$0.5$    & 7.24 & \textbf{7.31} & 47.27 & \textbf{47.44} & \textbf{58.87} & 58.38 \\
$0.75$   & 7.22 & 7.32 & \textbf{47.35} & 45.65 & 58.29 & 58.74 \\
$1.0$    & 7.23 & \textbf{7.31} & 46.50 & 46.25  & 58.17 & \textbf{59.14} \\

\bottomrule
\end{tabular}
\caption{Evaluation results on LLaMA-3.1-8B under different values of the balancing coefficient $\alpha$ in the Fisher-Hessian metric (W4A16 with RTN).}
\label{tab:coefficient}
% }
\end{table*}

\section{Conclusion and Limitations}
\label{sec:conclusion_limitations}
In this work, we introduce Fisher-Hessian Based Mixed-Format Quantization (FH-MFQ), which tackles the challenges of 4-bit quantization for large language models by moving beyond a single rigid data format. Our method analyzes the complementarity between FP4 and INT4, and proposes a dynamic selection strategy based on a Fisher-Hessian Importance Metric to assign either FP4 or INT4 formats to different channels. Experimental results demonstrate that our approach consistently outperforms methods using only INT4 or FP4 in isolation. Furthermore, our method can be naturally combined with widely used techniques in quantization, such as rotation transformations and error compensation schemes, yielding further improved quantization performance. A limitation of this work is that the compatibility of our approach with more quantization methods remains to be fully investigated, which is left for future research to further establish.
In conclusion, the proposed FH-MFQ can be seamlessly integrated into various quantization pipelines and effectively boosts the performance of LLM quantization, highlighting the potential of mixed-format quantization as a promising direction for low-bit LLM compression.
\bibliographystyle{unsrt}
\bibliography{refs}

@String(ICCV  = {ICCV})

@String(EMNLP  = {EMNLP})

@String(NIPS  = {NeurIPS})

@String(ICME  =	{ICME})

@String(ICLR  = {ICLR})

@String(ICML  = {ICML})

@String(ISCA = {ISCA})

@String(AAAI = {AAAI})

@String(PMLR = {PMLR})

@article{lecun1989optimal,
  title={Optimal brain damage},
  author={LeCun, Yann and Denker, John and Solla, Sara},
  journal=NIPS,
  volume={2},
  year={1989}
}

@inproceedings{kim2023squeezellm,
  title={SqueezeLLM: Dense-and-Sparse Quantization},
  author={Kim, Sehoon and Hooper, Coleman Richard Charles and Gholami, Amir and Dong, Zhen and Li, Xiuyu and Shen, Sheng and Mahoney, Michael W and Keutzer, Kurt},
  booktitle=ICML,
  pages={23901--23923},
  year={2024}
}

@inproceedings{frantar2022gptq,
  title={OPTQ: Accurate post-training quantization for generative pre-trained transformers},
  author={Frantar, Elias and Ashkboos, Saleh and Hoefler, Torsten and Alistarh, Dan-Adrian},
  booktitle=ICLR,
  year={2023}
}

@inproceedings{tseng2024quip2,
  title={QuIP $\# $: Even Better LLM Quantization with Hadamard Incoherence and Lattice Codebooks},
  author={Tseng, Albert and Chee, Jerry and Sun, Qingyao and Kuleshov, Volodymyr and De Sa, Christopher},
  booktitle=ICML,
  pages={48630--48656},
  year={2024},
  organization={PMLR}
}

@article{lin2024awq,
  title={Awq: Activation-aware weight quantization for on-device llm compression and acceleration},
  author={Lin, Ji and Tang, Jiaming and Tang, Haotian and et al.},
  journal={MLSys},
  volume={6},
  pages={87--100},
  year={2024}
}

@inproceedings{darvish2023shared,
  title={With shared microexponents, a little shifting goes a long way},
  author={Darvish Rouhani, Bita and Zhao, Ritchie and Elango, Venmugil and Shafipour, Rasoul and Hall, Mathew and Mesmakhosroshahi, Maral and More, Ankit and Melnick, Levi and Golub, Maximilian and Varatkar, Girish and others},
  booktitle=ISCA,
  pages={1--13},
  year={2023}
}

@article{shannon1948mathematical,
  title={A mathematical theory of communication},
  author={Shannon, Claude Elwood},
  journal={Bell Syst. Tech. J.},
  volume={27},
  number={3},
  pages={379--423},
  year={1948},
  publisher={Nokia Bell Labs}
}

@article{pearson1900x,
  title={X. On the criterion that a given system of deviations from the probable in the case of a correlated system of variables is such that it can be reasonably supposed to have arisen from random sampling},
  author={Pearson, Karl},
  journal={Philos. Mag.},
  volume={50},
  number={302},
  pages={157--175},
  year={1900},
  publisher={Taylor \& Francis}
}

@book{gini1912variabilita,
   author    = {Corrado Gini},
  title     = {Variabilit{\`a} e mutabilit{\`a}},
  year      = {1912},
  address   = {Bologna, Italy},
  publisher = {Tipografia di P. Cuppini}
}

@inproceedings{xiao2023smoothquant,
  title={Smoothquant: Accurate and efficient post-training quantization for large language models},
  author={Xiao, Guangxuan and Lin, Ji and Seznec, Mickael and et al.},
  booktitle=ICML,
  pages={38087--38099},
  year={2023},
  organization={PMLR}
}

@article{ashkboos2024quarot,
  title={Quarot: Outlier-free 4-bit inference in rotated llms},
  author={Ashkboos, Saleh and Mohtashami, Amirkeivan and Croci, Maximilian L and et al.},
  journal=NIPS,
  volume={37},
  pages={100213--100240},
  year={2024}
}

@inproceedings{liu2024spinquant,
  title={SpinQuant: LLM Quantization with Learned Rotations},
  author={Liu, Zechun and Zhao, Changsheng and Fedorov, Igor and Soran, Bilge and Choudhary, Dhruv and Krishnamoorthi, Raghuraman and Chandra, Vikas and Tian, Yuandong and Blankevoort, Tijmen},
  booktitle=ICLR,
  year={2025}
}

@inproceedings{huang2025slim,
  title={SliM-LLM: Salience-Driven Mixed-Precision Quantization for Large Language Models},
  author={Huang, Wei and Qin, Haotong and Liu, Yangdong and et al.},
  booktitle=ICML,
  pages={25672--25692},
  year={2025}
}

@inproceedings{chenprogressive,
  title={Progressive Mixed-Precision Decoding for Efficient LLM Inference},
  author={Chen, Hao Mark and Tan, Fuwen and Kouris, Alexandros and et al.},
  booktitle=ICLR,
  year={2025}
}

@article{chee2023quip,
  title={Quip: 2-bit quantization of large language models with guarantees},
  author={Chee, Jerry and Cai, Yaohui and Kuleshov, Volodymyr and De Sa, Christopher M},
  journal=NIPS,
  volume={36},
  pages={4396--4429},
  year={2023}
}

@inproceedings{li2023llm,
  title={Llm-mq: Mixed-precision quantization for efficient llm deployment},
  author={Li, Shiyao and Ning, Xuefei and Hong, Ke and et al.},
  booktitle={ENLSP @ NeurIPS},
  volume={9},
  pages={3},
  year={2023}
}

@InProceedings{Dong_2019_ICCV,
author = {Dong, Zhen and Yao, Zhewei and Gholami, Amir and Mahoney, Michael W. and Keutzer, Kurt},
title = {HAWQ: Hessian AWare Quantization of Neural Networks With Mixed-Precision},
booktitle = ICCV,
pages={293--302},
year = {2019}
}

@article{clark2019boolq,
  title={Boolq: Exploring the surprising difficulty of natural yes/no questions},
  author={Clark, Christopher and Lee, Kenton and Chang, Ming-Wei and et al.},
  journal={arXiv preprint arXiv:1905.10044},
  year={2019}
}

@article{zellers2019hellaswag,
  title={Hellaswag: Can a machine really finish your sentence?},
  author={Zellers, Rowan and Holtzman, Ari and Bisk, Yonatan and et al.},
  journal={arXiv prepr   arXiv:1905.07830},
  year={2019}
}

@manual{nvfp4,
title = {BlockScaling: NVFP4 Datatype},
author = {{NVIDIA Corporation}},
year = {2021},
howpublished ="\url{https://docs.nvidia.com/deeplearning/cudnn/frontend/v1.10.0/operations/BlockScaling.html}"
}

@inproceedings{shao2023omniquant,
  title={OmniQuant: Omnidirectionally Calibrated Quantization for Large Language Models},
  author={Shao, Wenqi and Chen, Mengzhao and Zhang, Zhaoyang and Xu, Peng and Zhao, Lirui and Li, Zhiqian and Zhang, Kaipeng and Gao, Peng and Qiao, Yu and Luo, Ping},
  booktitle=ICLR,
  pages={1--12},
  year={2024}
}

@inproceedings{bisk2020piqa,
  title={Piqa: Reasoning about physical commonsense in natural language},
  author={Bisk, Yonatan and Zellers, Rowan and Gao, Jianfeng and et al.},
  booktitle=AAAI,
  pages={7432--7439},
  year={2020},
  note={Vol. 34, No. 5}
}

@inproceedings{zhang2024integer,
  title={Integer or floating point? new outlooks for low-bit quantization on large language models},
  author={Zhang, Yijia and Zhao, Lingran and Cao, Shijie and Zhang, Sicheng and Wang, Wenqiang and Cao, Ting and Yang, Fan and Yang, Mao and Zhang, Shanghang and Xu, Ningyi},
  booktitle=ICME,
  pages={1--6},
  year={2024}
}

@inproceedings{liu2023llm,
  title={LLM-FP4: 4-Bit Floating-Point Quantized Transformers},
  author={Liu, Shih-yang and Liu, Zechun and Huang, Xijie and Dong, Pingcheng and Cheng, Kwang-Ting},
  booktitle=EMNLP,
year={2023},
  
}

@article{lin2024duquant,
  title={Duquant: Distributing outliers via dual transformation makes stronger quantized llms},
  author={Lin, Haokun and Xu, Haobo and Wu, Yichen and et al.},
  journal=NIPS,
  volume={37},
  pages={87766--87800},
  year={2024}
}

@inproceedings{sunflatquant,
  title={FlatQuant: Flatness Matters for LLM Quantization},
  author={Sun, Yuxuan and Liu, Ruikang and Bai, Haoli and Bao, Han and Zhao, Kang and Li, Yuening and Hu, Jiaxin and Yu, Xianzhi and Hou, Lu and Yuan, Chun and others},
  booktitle=ICML,
  pages={57587--57613},
  year={2025},
  organization={PMLR}
}

@article{hassibi1992second,
  title={Second order derivatives for network pruning: Optimal brain surgeon},
  author={Hassibi, Babak and Stork, David},
  journal=NIPS,
  volume={5},
  year={1992}
}

@article{hendryckstest2021,
  title={Measuring Massive Multitask Language Understanding},
  author={Dan Hendrycks and Collin Burns and Steven Basart and et al.},
  journal=ICLR,
  year={2021}
}

@article{boratko2018systematic,
  title={A systematic classification of knowledge, reasoning, and context within the ARC dataset},
  author={Boratko, Michael and Padigela, Harshit and Mikkilineni, Divyendra and et al.},
  journal={arXiv preprint arXiv:1806.00358},
  year={2018}
}

@article{touvron2023llama2,
  title={Llama 2: Open foundation and fine-tuned chat models},
  author={Touvron, Hugo and Martin, Louis and Stone, Kevin and Albert, Peter and Almahairi, Amjad and Babaei, Yasmine and Bashlykov, Nikolay and Batra, Soumya and Bhargava, Prajjwal and Bhosale, Shruti and others},
  journal={arXiv preprint arXiv:2307.09288},
  year={2023}
}

@article{llama3herd2024,
  title={The Llama 3 Herd of Models},
  author={Dubey, Abhimanyu and Jauhri, Abhinav and Pandey, Abhinav and Keneally, Agastya and Bogdet, Akhil and Ajayi, Ananda and others},
  journal={arXiv preprint arXiv:2407.21783},
  year={2024}
}

@article{gao2020pile,
  title={The pile: An 800gb dataset of diverse text for language modeling},
  author={Gao, Leo and Biderman, Stella and Black, Sid and Golding, Laurence and Hoppe, Travis and Foster, Charles and Phang, Jason and He, Horace and Thite, Anish and Nabeshima, Noa and others},
  journal={arXiv preprint arXiv:2101.00027},
  year={2020}
}

@article{dettmers2022gpt3,
  title={Gpt3. int8 (): 8-bit matrix multiplication for transformers at scale},
  author={Dettmers, Tim and Lewis, Mike and Belkada, Younes and Zettlemoyer, Luke},
  journal=NIPS,
  volume={35},
  pages={30318--30332},
  year={2022}
}

@inproceedings{dongstbllm,
  title={STBLLM: Breaking the 1-Bit Barrier with Structured Binary LLMs},
  author={Dong, Peijie and Li, Lujun and Zhong, Yuedong and Du, DaYou and FAN, Ruibo and Chen, Yuhan and Tang, Zhenheng and Wang, Qiang and Xue, Wei and Guo, Yike and others},
  booktitle=ICLR,
  pages={1-15},
  year={2025}
}

@inproceedings{liarb,
  title={ARB-LLM: Alternating Refined Binarizations for Large Language Models},
  author={Li, Zhiteng and Yan, Xianglong and Zhang, Tianao and Qin, Haotong and Xie, Dong and Tian, Jiang and Kong, Linghe and Zhang, Yulun and Yang, Xiaokang and others},
  booktitle=ICLR,
  year={2025}
}

@article{merity2016pointer,
  title={Pointer sentinel mixture models},
  author={Merity, Stephen and Xiong, Caiming and Bradbury, James and Socher, Richard},
  journal={arXiv preprint arXiv:1609.07843},
  year={2016}
}

@article{banner2019post,
  title={Post training 4-bit quantization of convolutional networks for rapid-deployment},
  author={Banner, Ron and Nahshan, Yury and Soudry, Daniel},
  journal=NIPS,
  volume={32},
  year={2019}
}

@article{brown2020language,
  title={Language models are few-shot learners},
  author={Brown, Tom and Mann, Benjamin and Ryder, Nick and Subbiah, Melanie and Kaplan, Jared D and Dhariwal, Prafulla and Neelakantan, Arvind and Shyam, Pranav and Sastry, Girish and Askell, Amanda and others},
  journal=NIPS,
  volume={33},
  pages={1877--1901},
  year={2020}
}

\appendix

% \section{Technical appendices and supplementary material}
% Technical appendices with additional results, figures, graphs, and proofs may be submitted with the paper submission before the full submission deadline (see above). You can upload a ZIP file for videos or code, but do not upload a separate PDF file for the appendix. There is no page limit for the technical appendices. 

% Note: Think of the appendix as ``optional reading'' for reviewers. The paper must be able to stand alone without the appendix; for example, adding critical experiments that support the main claims to an appendix is inappropriate. 

% %%%%%%%%%%%%%%%%%%%%%%%%%%%%%%%%%%%%%%%%%%%%%%%%%%%%%%%%%%%%
% \section{Licenses of Assets}
% \label{sec:license}
% All models and datasets used in this work are credited and used under their respective licenses. 
% Detailed terms of use are provided in Tab. \ref{tab:licenses}.
% \begin{table}[h]
% \centering
% \caption{Licenses of Models and Datasets.}
% \begin{tabular}{lll}
% \hline
% \textbf{Asset} & \textbf{License} & \textbf{Reference} \\ \hline
% Llama 2 / 3 & Llama Community License & \cite{touvron2023llama2,llama3herd2024} \\
% Uncopyrighted Pile & CC0 / Public Domain & \cite{gao2020pile} \\
% WikiText-2 & CC BY-SA 3.0 & \cite{merity2016pointer} \\
% MMLU & MIT & \cite{hendryckstest2021} \\
% ARC & CC BY-SA 4.0 & \cite{boratko2018systematic} \\
% HellaSwag & MIT & \cite{zellers2019hellaswag} \\
% BoolQ & CC BY-SA 3.0 & \cite{clark2019boolq} \\
% PIQA & Academic Use & \cite{bisk2020piqa} \\ \hline
% \end{tabular}
% \label{tab:licenses}
% \end{table}
% \newpage
% \input{checklist.tex}

\end{document}